\pdfoutput=1
\documentclass[runningheads]{llncs}
\usepackage[T1]{fontenc}
\usepackage{graphicx}
\usepackage{amsmath}
\usepackage{bbding}
\usepackage{color}
\usepackage{hyperref}

\begin{document}
\title{AFORTS: Reflective Tree Search with Pareto Guidance for Agentic Workflow Optimization\thanks{This preprint has not undergone peer review. A revised version of this contribution has been accepted at the 15th International Symposium on Information and Communication Technology (SOICT 2026) and will appear in the conference proceedings published by Springer.}}
\titlerunning{Reflective Tree Search with Pareto Guidance}
%
\author{Viet~Anh~Nguyen\inst{1}\orcidID{0009-0000-7161-3451} \and
Tue~Minh~Truong\inst{1}\orcidID{0009-0006-8266-1372} \and
Gia~Nam~Vu\inst{1}\orcidID{0009-0004-3954-3392} \and
Thi~Ha~Nguyen\inst{2}\orcidID{0009-0006-6009-3095} \and
Vu~Tuan~Dat~Pham\inst{1}\textsuperscript{(\Envelope)}\orcidID{0009-0002-2972-5403}}
\authorrunning{V. A. Nguyen et al.}
%
\institute{Hanoi University of Science and Technology, Hanoi, Vietnam\\
\email{vietanhm6a@gmail.com, truongtueminh6390@gmail.com, vgnam112358@gmail.com, pvtd264@gmail.com} \and
VNU University of Science, Hanoi, Vietnam\\
\email{nth13032021@gmail.com}}
\maketitle              
\begin{abstract}
Large language model (LLM) agents increasingly rely on agentic workflows to
coordinate reasoning, tool use, and multi-step execution. Automatically
improving these workflows remains challenging: aggregate task scores provide
limited guidance about what should be changed, quality improvements may incur
substantial inference cost, and stochastic execution can make small observed
gains unreliable. We introduce Agentic Flow Optimization via Reflective Tree
Search (AFORTS), a framework for evidence-guided workflow refinement with
Pareto-guided tree search. AFORTS uses failed development examples,
block-level execution traces, and search history to determine whether a
candidate should be refined structurally or at the instruction level. During
search, bounded Pareto summaries preserve diverse quality-cost alternatives,
while resampled preferences guide exploration toward different operating
points. A confidence-aware final archive further reduces the influence of
uncertain improvements. Across six benchmarks spanning mathematical reasoning,
code generation, and reading comprehension, AFORTS achieves the best
performance on five of the six benchmarks and the highest average score of
85.19. On MBPP, AFORTS reaches
82.70\% pass@1, improving over the strongest automated baseline by 2.35 points
while using 15.6\% fewer inference tokens and 55.7\% lower inference cost.

\end{abstract}
\section{Introduction}

Large language model (LLM) agents have demonstrated strong capabilities across reasoning-intensive and interactive tasks by augmenting individual model calls with structured reasoning, external tools, memory, planning, and multi-agent interaction~\cite{radford2018improving,brown2020language,luo2025large}. Agentic workflows such as Chain-of-Thought~\cite{wei2022chain}, Tree-of-Thought~\cite{yao2023tree}, ReAct~\cite{yao2023react}, Self-Refine~\cite{madaan2023selfrefine}, Reflexion~\cite{shinn2023reflexion}, and multi-agent debate~\cite{du2024debate} organize these capabilities into structured computational processes. More sophisticated systems further incorporate tools~\cite{schick2023toolformer}, memory~\cite{park2023generativeagents}, and planning~\cite{wang2024voyager}. As these workflows grow in complexity, manually designing and refining them becomes increasingly difficult, motivating automated agentic workflow optimization.

Recent work has progressively expanded the scope of automated optimization. DSPy improves instructions within largely fixed programs~\cite{khattab2024dspy}, whereas GPTSwarm jointly optimizes node prompts and graph connectivity~\cite{zhuge2024gptswarm}. ADAS searches executable agent programs in code space~\cite{hu2025adas}, AFlow applies Monte Carlo tree search to workflow generation~\cite{zhang2025aflow}, AgentSquare searches modular agent designs~\cite{shang2025agentsquare}, and MaAS learns query-conditioned distributions over agentic architectures~\cite{zhang2025maas}. More recent systems further broaden this scope: MASS jointly optimizes prompts and communication topology~\cite{zhou2026mass}, while AgentSwift searches workflows together with memory, planning, and tool-use components~\cite{li2026agentswift}. Collectively, these methods establish agentic system design as an optimization problem rather than a purely manual engineering process.

However, making workflows searchable does not specify how an underperforming candidate should be improved. Aggregate task scores indicate whether one workflow performs better than another, but provide limited information about the source of failure. Execution traces can expose intermediate behavior and offer richer diagnostic feedback~\cite{cheng2024trace}. A failure may arise from an ineffective local instruction~\cite{khattab2024dspy} or from a missing structural capability such as decomposition, verification, routing, or recovery~\cite{zhang2025aflow,zhou2026mass}, and the appropriate interventions differ. Workflow refinement must also account for resource use: additional agents, reasoning stages, or verification steps may improve task quality while increasing token usage, latency, tool calls, and monetary cost~\cite{zhang2025aflow,zhang2025maas}. Finally, because LLM execution is stochastic, small observed gains may reflect evaluation noise rather than reliable improvements~\cite{hu2025adas,li2026agentswift}. Effective workflow optimization therefore requires guidance about what to modify, a way to preserve useful quality-cost alternatives during search, and safeguards against selecting candidates based on noisy improvements.

To address these challenges, we introduce \textbf{AFORTS}, short for Agentic
Flow Optimization via Reflective Tree Search, an automated framework for
evidence-guided workflow refinement. AFORTS represents each search state as a
complete executable typed workflow. A reflective analyst uses failed
development examples, block-level execution traces, and prior search outcomes
to determine whether the next refinement should modify workflow structure or
a local instruction, after which a proposer generates a valid executable edit.
AFORTS organizes these refinements with Pareto-guided Monte Carlo Tree
Search~\cite{kocsis2006bandit,wang2012multiobjective}. Rather than reducing
each candidate to a single fixed utility, the search retains multiple
nondominated quality-cost outcomes and resamples preferences across iterations
to explore different operating points. After search, confidence-aware
comparisons are used to construct a compact archive of reliable workflow
alternatives.

We evaluate AFORTS on six benchmarks spanning mathematical reasoning,
code generation, and reading comprehension. AFORTS achieves the best
performance on five of the six benchmarks and the highest average score
of 85.19, while also improving inference efficiency over strong automated
workflow-search baselines. Our main contributions are as follows:

\begin{itemize}
\renewcommand{\labelitemi}{\textbullet}

\item We introduce AFORTS, an automated workflow optimization framework that uses execution evidence and search history to distinguish structural from instruction-level refinements.

\item We develop a Pareto-guided reflective tree search that preserves diverse quality-cost alternatives and varies search preferences across iterations rather than committing to a single fixed operating point.

\item We demonstrate strong performance across diverse reasoning, code generation, and question answering tasks together with substantial inference-efficiency gains.

\end{itemize}

\section{Related Work}

\subsection{Automated Agentic Workflow Optimization}
Recent work has increasingly automated the design of agentic systems. Early approaches optimize individual components of predefined systems, including prompts~\cite{khattab2024dspy} and communication structures~\cite{zhuge2024gptswarm}. More recent methods broaden the optimization space to complete workflows or agent architectures. ADAS searches executable agent programs using a meta-agent~\cite{hu2025adas}, while AFlow formulates workflow generation as Monte Carlo tree search over code-represented workflows~\cite{zhang2025aflow}. AgentSquare explores modular agent configurations~\cite{shang2025agentsquare}, MaAS learns a query-conditioned distribution over agentic architectures~\cite{zhang2025maas}, and AgentSwift extends automated search to workflows together with memory, planning, and tool-use components~\cite{li2026agentswift}. These methods also differ in how search feedback is used: AFlow incorporates previous modifications and execution outcomes into subsequent expansion~\cite{zhang2025aflow}, while AgentSwift uses failure cases during refinement~\cite{li2026agentswift}. Execution-trace optimization further shows that intermediate traces can provide richer optimization signals than terminal scores alone~\cite{cheng2024trace}. However, these approaches generally optimize toward a single solution or architecture distribution, potentially discarding workflows that offer different quality–cost trade-offs. Preserving nondominated workflows keeps these alternative operating points available for deployment under different resource constraints\cite{xiao2026agentevo}.

\subsection{Multi-Objective Search}
Multi-objective decision making considers settings in which several potentially conflicting objectives must be balanced, and a single fixed scalarization may not capture all useful trade-offs~\cite{Roijers_2013,hayes2022practical}. A common alternative is to represent a set of solutions through Pareto dominance, allowing different operating points to be retained rather than selecting one trade-off in advance. This idea has been incorporated into reinforcement learning through methods such as Pareto Q-learning~\cite{van2014multi}, and into tree-based planning through multi-objective Monte Carlo tree search~\cite{wang2012multiobjective}. Related work has also studied decision making when the relative importance of objectives changes over time~\cite{abels2019dynamic}. AFORTS draws on these ideas as search guidance: each branch retains multiple nondominated quality-cost outcomes, while the preference used during tree selection is resampled across search iterations.

\section{Method}
\label{sec:method}
\subsection{Workflow Representation and Evaluation}
\label{sec:workflow_representation}
\begin{figure}[t]
\centering
\includegraphics[width=\textwidth]{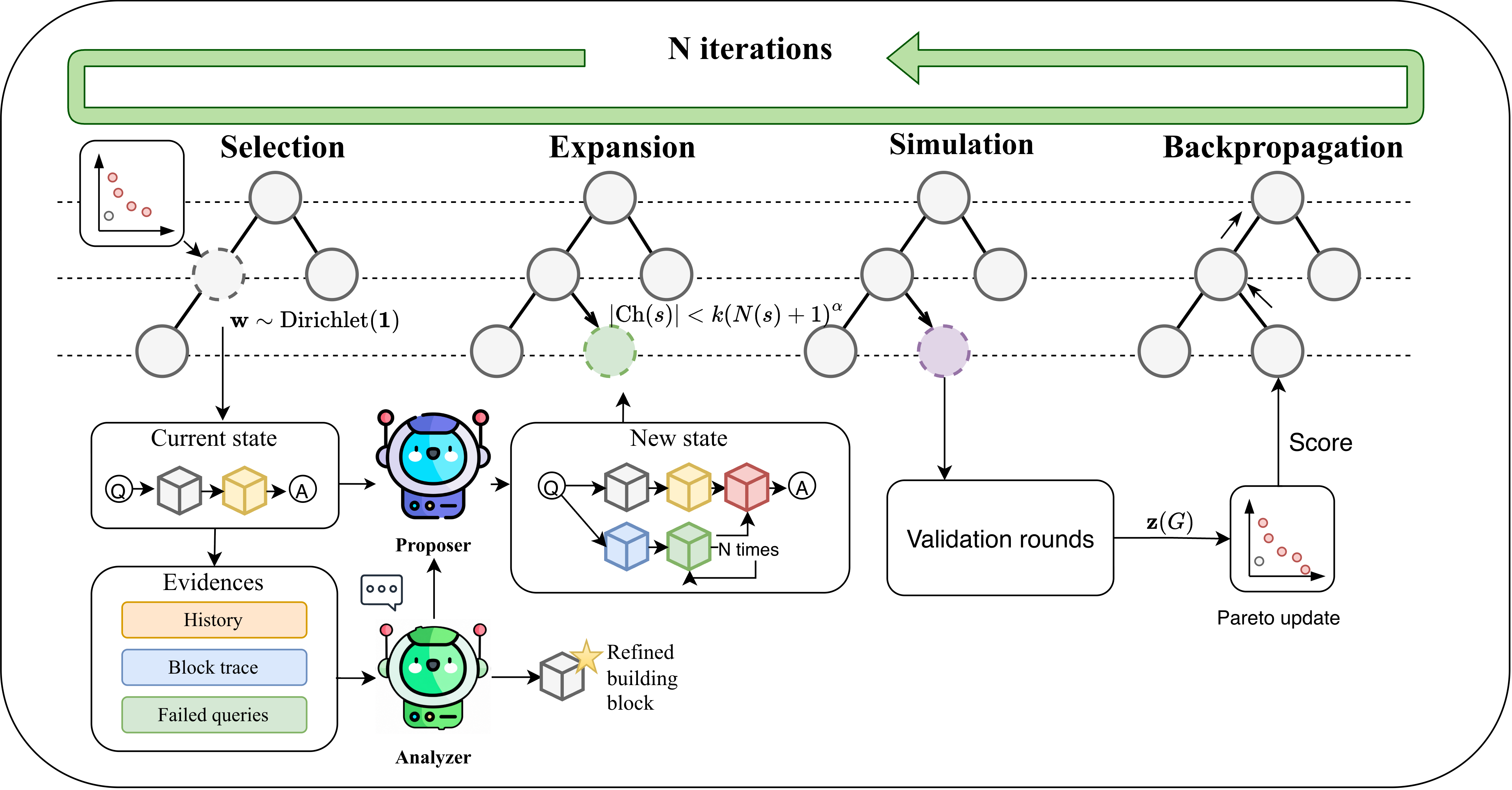}
\caption{Overview of AFORTS. Typed building blocks and workflow patterns define the search space. At each iteration, Pareto-aware selection chooses an executable workflow, the analyst and proposer generate an evidence-guided refinement, validation produces a quality-cost evaluation profile, and the result is propagated through the search tree.}
\label{fig:aforts_overview}
\end{figure}

Figure~\ref{fig:aforts_overview} illustrates the overall workflow of AFORTS. Starting from executable seed workflows, AFORTS repeatedly selects a candidate under a sampled quality-cost preference, uses execution evidence and search history to determine how the candidate should be refined, and evaluates the resulting workflow. Search outcomes are propagated through the tree using Pareto summaries rather than a single scalar reward. After search, AFORTS applies confidence-aware comparisons to the evaluated workflows and returns a compact archive of reliable quality-cost alternatives.

\begin{figure}[t]
\centering
\includegraphics[width=\textwidth]{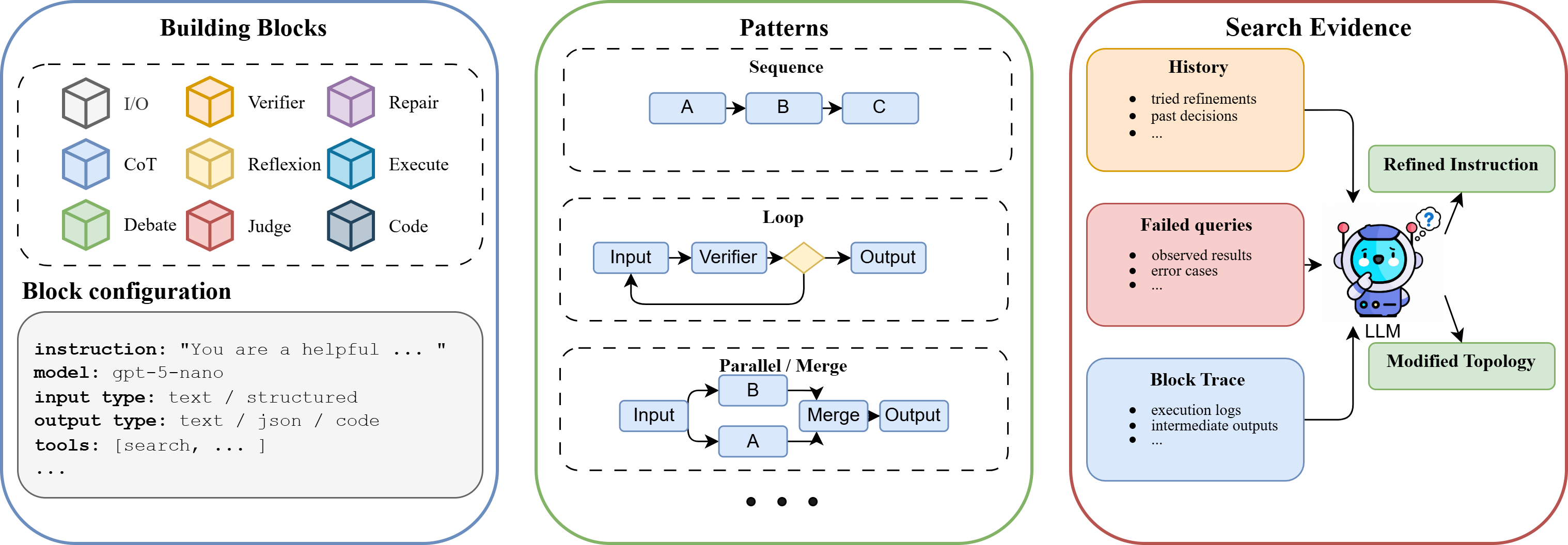}
\caption{Workflow representation and evidence-guided refinement in AFORTS. Typed building blocks are composed using reusable patterns, while search history, failed queries, and block-level traces guide structural or instruction-level refinement.}
\label{fig:reflective_refinement}
\end{figure}

\paragraph{Workflow Representation.}
As illustrated in Fig.~\ref{fig:reflective_refinement}, AFORTS represents
each workflow as a composition of typed model-calling and tool-using blocks.
Let \(\mathcal{Q}\) and \(\mathcal{A}\) denote the query and answer types, and let
\(\mathcal{G}\) denote the space of feasible agentic workflows. Each workflow
\(G\in\mathcal{G}\) is a complete executable program mapping a query
\(q\in\mathcal{Q}\) to an answer in \(\mathcal{A}\). The declared block
interfaces are connected through sequential composition, parallel branches
followed by a merge, or bounded control-flow loops. A candidate is retained only if all required inputs are produced by preceding blocks, block interfaces are type-compatible, every loop is bounded, and the workflow returns a valid answer. We additionally constrain workflow depth, size, and static resource usage:

\begin{equation}
\mathcal{G}
=
\left\{
G\ \middle|\
\begin{aligned}
&\operatorname{type}(G):\mathcal{Q}\rightarrow\mathcal{A},\quad
d(G)\leq d_{\max},\\
&|G|\leq n_{\max},\quad
C_{\mathrm{static}}(G)\leq B_{\mathrm{static}}
\end{aligned}
\right\}.
\label{eq:workflow_space}
\end{equation}
Thus, every state considered during search is directly executable.

\paragraph{Workflow Evaluation.}
Given a development set \(D_{\mathrm{dev}}=\{(q_i,y_i)\}_{i=1}^{n}\), let \(\xi_r\) denote the randomness of execution run \(r\), and let \(u(\cdot,\cdot)\) be a task-specific scoring function. Each run produces the maximization-form evaluation vector

\begin{equation}
\mathbf{z}_r(G)
=
\left(
\frac{1}{n}\sum_{i=1}^{n}
u\!\left(G(q_i;\xi_r),y_i\right),
-C_{\mathrm{tok},r}(G),
-C_{\mathrm{lat},r}(G),
-C_{\mathrm{tool},r}(G)
\right).
\label{eq:objective_vector}
\end{equation}
AFORTS records these quantities separately and uses them as quality and resource signals during Pareto-guided search.

\subsection{Evidence-Guided Reflective Refinement}
\label{sec:reflective_refinement}

AFORTS conditions each refinement on execution evidence and prior search
outcomes. For a selected state \(s\) with workflow \(G_s\), the evidence is

\begin{equation}
\mathcal{E}(s)
=
\left(
\left\{\bigl(q_i,G_s(q_i),y_i,\tau_i(G_s)\bigr)\right\}_{i\in\mathcal{I}_s^-},
\left\{\bigl(a,\Delta\mathbf{z}_s(a)\bigr)\right\}_{a\in\mathcal{H}_s}
\right),
\label{eq:refinement_evidence}
\end{equation}
where \(\mathcal{I}_s^-\) indexes failed development queries,
\(\tau_i(G_s)\) is the block-level execution trace on query \(q_i\), and
\(\mathcal{H}_s\) stores previously explored refinements \(a\) together with
their observed quality--cost changes \(\Delta\mathbf{z}_s(a)\).
Failed-query traces reveal where the current workflow fails, while search
history indicates how earlier edits affected its behavior
(Fig.~\ref{fig:reflective_refinement})~\cite{cheng2024trace}.
A reflective analyst maps \(\mathcal{E}(s)\) to a refinement direction
\(\delta_s\), choosing either \textsc{Structure} or \textsc{Instruction}.
Structural edits add, replace, or reconnect workflow components, whereas
instruction edits revise a model-calling block without changing the workflow
structure. Conditioned on this diagnosis, the proposer generates
\(G'=\operatorname{Propose}(G_s,\mathcal{E}(s),\delta_s)\), and invalid
candidates are rejected before execution.

\subsection{Pareto-Guided Monte Carlo Tree Search}
\label{sec:pareto_search}

AFORTS uses Monte Carlo tree search (MCTS)~\cite{kocsis2006bandit} to organize workflow exploration. MCTS has previously been applied to automated workflow optimization~\cite{zhang2025aflow}, and multi-objective extensions support vector-valued outcomes~\cite{wang2012multiobjective}. Each AFORTS state \(s\) corresponds to a complete workflow \(G_s\in\mathcal{G}\), and each outgoing edge represents a valid refinement. Because every state is executable, the simulation phase directly evaluates a generated workflow rather than completing a partial candidate through a rollout.

\paragraph{Selection.}
Each edge \(e\) maintains a bounded Pareto summary \(P_e\) of evaluation profiles observed in its subtree. A vector \(\mathbf{z}\) dominates \(\mathbf{z}'\), written \(\mathbf{z}\succ\mathbf{z}'\), if \(z_j\geq z'_j\) for every objective \(j\) and \(z_k>z'_k\) for at least one objective \(k\). Retaining nondominated outcomes allows an edge to represent multiple quality-cost operating points rather than one average reward. At each search iteration, AFORTS samples a preference vector and evaluates each edge under that preference:

\begin{equation}
\begin{aligned}
\mathbf{w}
&\sim
\operatorname{Dirichlet}(\mathbf{1}),\\
\psi_{\mathbf{w}}(\mathbf{z})
&=
-\max_j w_j\left|1-\widetilde{z}_j\right|,\\
Q_{\mathbf{w}}(e)
&=
\max_{\mathbf{z}\in P_e}\psi_{\mathbf{w}}(\mathbf{z}),
\end{aligned}
\label{eq:pareto_selection}
\end{equation}
where \(\widetilde{\mathbf{z}}\in[0,1]^m\) denotes an objective vector normalized over the ranges observed so far and \(\psi_{\mathbf{w}}\) is the weighted Chebyshev utility.
Tree traversal selects the edge maximizing

\begin{equation}
\operatorname{UCT}_{\mathbf{w}}(e)
=
\begin{cases}
+\infty, & N(e)=0,\\[2pt]
Q_{\mathbf{w}}(e)
+c_{\mathrm{uct}}
\sqrt{\dfrac{\log(N(s)+1)}{N(e)}}, & N(e)>0,
\end{cases}
\label{eq:uct}
\end{equation}
where \(N(s)\) and \(N(e)\) are the visit counts of state \(s\) and edge \(e\). Sampling a new preference at every iteration allows different quality-cost regions to guide the search over time.

\paragraph{Expansion.}
The rewrite space can be large, so AFORTS uses progressive widening. A new
child is permitted when
\(|\operatorname{Ch}(s)|<k_{\mathrm{pw}}(N(s)+1)^{\beta_{\mathrm{pw}}}\),
where \(k_{\mathrm{pw}}>0\) and \(0<\beta_{\mathrm{pw}}<1\). When expansion is
allowed, Sect.~\ref{sec:reflective_refinement} produces a candidate child;
otherwise, traversal continues according to Eq.~\ref{eq:uct}. Invalid and
duplicate candidates are discarded.
\paragraph{Simulation.}
A newly generated workflow \(G'\) is executed for \(R_{\mathrm{search}}\)
validation rounds, and the mean evaluation profile
\(\overline{\mathbf{z}}(G')=R_{\mathrm{search}}^{-1}
\sum_r\mathbf{z}_r(G')\) serves as the simulation outcome. Since each state
is already executable, no rollout is required to complete a partial workflow.

\paragraph{Backpropagation.}
The visit counts are updated along the selected path, and every traversed edge incorporates the new outcome:

\begin{equation}
P_e
\leftarrow
\operatorname{Compress}\!\left(
\operatorname{ND}\!\left(P_e\cup\{\overline{\mathbf{z}}(G')\}\right)
\right),
\label{eq:pareto_backpropagation}
\end{equation}
Here, \(\operatorname{ND}\) removes dominated profiles, while
\(\operatorname{Compress}\) limits the summary size by retaining objective-wise
extremes and removing profiles from the most crowded regions.

\subsection{Confidence-Aware Workflow Archive}
\label{sec:confidence_archive}

Search-time estimates may not reliably distinguish workflows with small
observed differences. AFORTS therefore reevaluates retained workflows on
matched development queries over repeated executions. For each workflow pair
$(G,H)$ and evaluation dimension $j$, paired query-level differences are
bootstrapped to obtain a one-sided lower confidence bound
$L_j^{(\alpha)}(G,H)$, where $\alpha$ is the significance level. Specifically,
the confidence-aware dominance criterion declares $G$ to dominate $H$ when
\begin{equation}
G\succ_{\alpha}H
\iff
\min_j L_j^{(\alpha)}(G,H)\geq 0
\ \land\ 
\max_j L_j^{(\alpha)}(G,H)>0.
\label{eq:confidence_aware_dominance}
\end{equation}
The final archive contains workflows that are not dominated by any other
reevaluated candidate under this confidence-aware criterion. If necessary,
AFORTS applies the same compression rule used during search to bound the
archive size.

\section{Experiments}
\label{sec:experiments}

\subsection{Experimental Setup}
\label{sec:experimental_setup}

\subsubsection{Benchmarks.}
We evaluate on six public benchmarks: GSM8K~\cite{cobbe2021training},
MATH~\cite{hendrycks2021measuring}, and MultiArith~\cite{roy2016solving} for
mathematical reasoning; HumanEval~\cite{chen2021evaluating} and
MBPP~\cite{austin2021program} for code generation; and
DROP~\cite{dua2019drop} for reading comprehension. Following
AFlow~\cite{zhang2025aflow}, we use a 1:4 development-test split. For MATH,
we follow Hong et al.~\cite{hong2024datainterpreter} and use the 617-problem
level-5 subset across four domains.

\subsubsection{Baselines.}
We compare AFORTS with three groups of baselines:
(1) single-agent reasoning methods, including Vanilla,
Chain-of-Thought (CoT)~\cite{wei2022chain},
ComplexCoT~\cite{fu2022complexity}, and
Self-Consistency with CoT (CoT-SC)~\cite{wang2022self};
(2) manually designed agentic methods, including
MedPrompt~\cite{nori2023can},
MultiPersona~\cite{wang2024unleashing}, and
LLM-Debate~\cite{du2024debate}; and
(3) automated agent-search methods, including
GPTSwarm~\cite{zhuge2024gptswarm},
ADAS~\cite{hu2025adas},
AFlow~\cite{zhang2025aflow}, and
MaAS~\cite{zhang2025maas}.
We re-evaluate all baselines under a common GPT-4o-mini execution setting,
using the same benchmark splits and evaluation metrics as AFlow.

\subsubsection{Implementation Details.}
We use \texttt{gpt-4o-mini}~\cite{openai2024gpt4omini} for workflow execution,
reflective analysis, and rewrite proposal, with the temperature set to $1.0$.
AFORTS runs for $T=20$ search iterations with random seed 42. For
Pareto-guided MCTS, we set the UCT exploration coefficient to $0.7$,
the progressive-widening parameters to $k_{\mathrm{pw}}=1.0$ and
$\beta_{\mathrm{pw}}=0.3$, and retain at most eight nondominated objective
vectors per edge.

\subsubsection{Evaluation Metrics.}
We report accuracy for GSM8K, MATH, and MultiArith, pass@1 for HumanEval
and MBPP~\cite{chen2021evaluating}, and F1 score for DROP. To evaluate
resource efficiency, we additionally report token consumption and inference cost.
Each method is evaluated three times, and we report the mean results. Higher
task scores are better, whereas lower resource consumption is preferred.

\subsection{Experimental Results and Analysis}
\label{sec:results}

\subsubsection{Main Results.}
Table~\ref{tab:main_results} reports the performance of AFORTS and the
baselines across all six benchmarks.

\begin{table}[!b]
\caption{Performance comparison across six benchmarks. The best result is
shown in bold and the runner-up is underlined.}
\label{tab:main_results}
\centering
\small
\setlength{\tabcolsep}{3.5pt}
\resizebox{\textwidth}{!}{%
\begin{tabular}{lccccccc}
\hline
Method & GSM8K & MATH & MBPP & HumanEval & DROP & MultiArith & Avg. \\
\hline
\multicolumn{8}{c}{\textbf{Single-Agent Reasoning Methods}} \\
\hline
Vanilla & 87.96 & 53.50 & 72.29 & 85.75 & 52.93 & 94.40 & 74.47 \\
CoT~\cite{wei2022chain} & 91.47 & 53.15 & 70.67 & 84.73 & 78.41 & 96.58 & 79.17 \\
ComplexCoT~\cite{fu2022complexity} & 92.23 & 47.33 & 72.43 & 87.02 & 79.64 & 95.12 & 78.96 \\
CoT-SC~\cite{wang2022self} & 87.57 & 52.88 & 72.73 & 87.02 & 73.95 & 96.70 & 78.48 \\
\hline
\multicolumn{8}{c}{\textbf{Manually Designed Agentic Methods}} \\
\hline
MedPrompt~\cite{nori2023can} & 91.27 & 53.50 & 72.14 & 86.26 & 69.78 & 95.54 & 78.08 \\
MultiPersona~\cite{wang2024unleashing} & 85.97 & 47.33 & 69.50 & 83.97 & 70.75 & 92.46 & 75.00 \\
LLM-Debate~\cite{du2024debate} & 93.18 & 58.23 & 72.14 & 89.31 & 67.85 & 97.84 & 79.76 \\
\hline
\multicolumn{8}{c}{\textbf{Automated Agent-Search Methods}} \\
\hline
GPTSwarm~\cite{zhuge2024gptswarm} & 89.14 & 52.81 & 77.43 & 89.05 & 78.57 & 96.79 & 80.63 \\
ADAS~\cite{hu2025adas} & 86.12 & 43.18 & 71.26 & 84.19 & 68.13 & 96.02 & 74.82 \\
AFlow~\cite{zhang2025aflow} & 93.17 & 60.62 & 79.56 & 90.84 & \underline{80.40} & 97.62 & 83.70 \\
MaAS~\cite{zhang2025maas} & \underline{93.45} & \underline{61.66} & \underline{80.35} & \textbf{93.13} & 79.54 & \underline{97.91} & \underline{84.34} \\
\hline
Ours & \textbf{93.56} & \textbf{61.93} & \textbf{82.70} & \underline{92.36} & \textbf{82.30} & \textbf{98.31} & \textbf{85.19} \\
\hline
\end{tabular}
}
\end{table}

AFORTS achieves the highest average score of 85.19 and ranks first on five of
the six benchmarks, covering mathematical reasoning, code generation, and
reading comprehension. Compared with CoT, the strongest single-agent baseline
on average, and LLM-Debate, the strongest manually designed agentic baseline,
AFORTS improves the average score by 6.02 and 5.43 points, respectively. These
results indicate that the gains of AFORTS are not restricted to a single task
family.

Among automated agent-search methods, MaAS is the strongest baseline with an
average score of 84.34, followed by AFlow at 83.70. AFORTS improves over MaAS
by 0.85 points on average and outperforms it on five of the six benchmarks. The
improvements are particularly pronounced on MBPP and DROP, where AFORTS
exceeds the strongest competing result by 2.35 and 1.90 points, respectively.
On GSM8K, MATH, and MultiArith, where the strongest automated baselines are
already competitive, AFORTS still obtains gains of 0.11, 0.27, and 0.40
points. HumanEval is the only exception: AFORTS reaches a pass@1 score of
92.36, compared with 93.13 for MaAS.

\subsubsection{Quality-Cost Trade-offs.}
\begin{figure}[!ht]
\centering
\includegraphics[width=\textwidth]{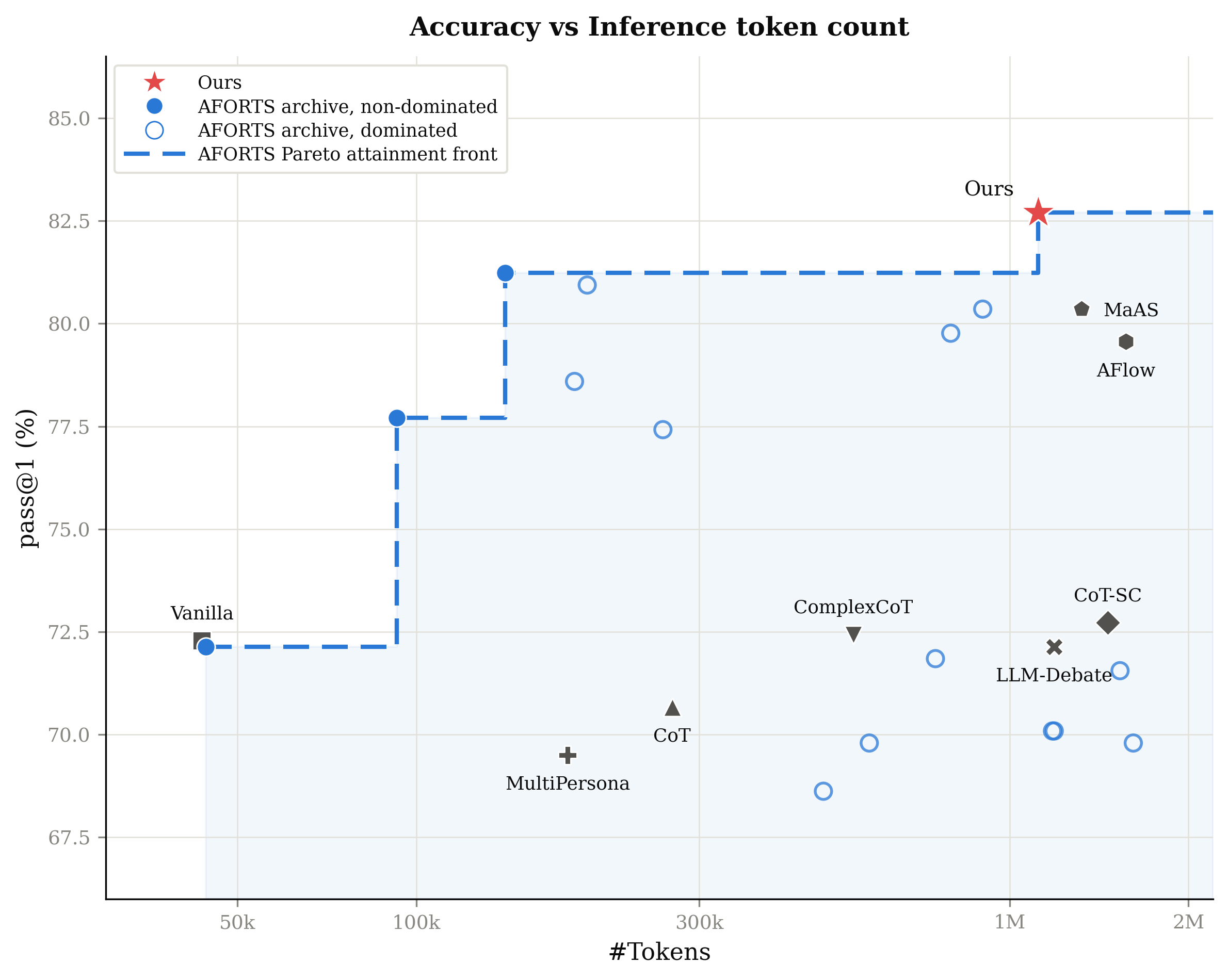}
\caption{Accuracy versus inference token usage on MBPP.}
\label{fig:quality_cost}
\end{figure}

Figure~\ref{fig:quality_cost} visualizes the workflows explored by AFORTS
under different inference budgets on MBPP.

The retained workflows span multiple quality-cost operating points. The
nondominated workflows form a frontier from low-cost configurations to the
selected high-performance workflow, while dominated candidates remain below
this frontier. This archive allows the deployment workflow to be selected
according to the available inference budget rather than a fixed preference.

Table~\ref{tab:efficiency} further compares the selected AFORTS workflow with
representative baselines. Training statistics capture workflow optimization,
whereas inference statistics measure evaluation on the test set.

\begin{table}[!ht]
\caption{Training and inference efficiency on MBPP. Lower token usage and
cost are better, whereas higher accuracy is better.}
\label{tab:efficiency}
\centering
\small
\setlength{\tabcolsep}{3pt}
\resizebox{\textwidth}{!}{%
\begin{tabular}{lrrrrr}
\hline
Method & \multicolumn{2}{c}{Training} & \multicolumn{2}{c}{Inference} & Overall \\
\cline{2-3}\cline{4-5}\cline{6-6}
& Total Tokens & Cost (\$) & Total Tokens & Cost (\$) & Acc. (\%) \\
\hline
Vanilla & -- & -- & 43,575 & 0.02 & 72.29 \\
CoT~\cite{wei2022chain} & -- & -- & 269,886 & 0.05 & 70.67 \\
CoT-SC~\cite{wang2022self} & -- & -- & 1,464,115 & 0.26 & 72.73 \\
MultiPersona~\cite{wang2024unleashing} & -- & -- & 179,970 & 0.08 & 69.50 \\
LLM-Debate~\cite{du2024debate} & -- & -- & 1,188,783 & 0.26 & 72.14 \\
AFlow~\cite{zhang2025aflow} & 3,690,005 & 1.38 & 1,569,832 & 0.34 & 79.56 \\
MaAS~\cite{zhang2025maas} & \textbf{1,141,808} & \textbf{0.53} & 1,321,757 & 0.61 & 80.35 \\
Ours & 2,403,248 & 0.54 & \textbf{1,115,680} & \textbf{0.27} & \textbf{82.70} \\
\hline
\end{tabular}
}
\end{table}

Monetary costs are estimated for all methods using the same GPT-4o-mini
pricing rates, with input and output tokens priced separately. Because these
rates differ, total cost depends on the input-output token mix, not only on
the total number of tokens. Under this accounting, AFORTS achieves 82.70\%
pass@1 with 1.12 million inference tokens at a cost of \$0.27, compared with
80.35\% pass@1, 1.32 million tokens, and \$0.61 for MaAS, and 79.56\%
pass@1, 1.57 million tokens, and \$0.34 for AFlow. Relative to MaAS and
AFlow, AFORTS uses 15.6\% and 28.9\% fewer inference tokens and incurs
55.7\% and 20.6\% lower inference costs, respectively. Although AFORTS uses
more search tokens than MaAS, it uses fewer than AFlow. This optimization
cost is incurred once, whereas inference savings accumulate as the
discovered workflow is reused.

\subsection{Ablation Study}
\label{sec:ablation}

To assess the contribution of the main components of AFORTS, we compare the
full method with variants that remove the analyst, instruction refinement,
Pareto-guided MCTS, or the confidence-aware workflow archive, while keeping
the search and evaluation budgets unchanged.

\begin{table}[!ht]
\caption{Ablation study on HumanEval. Differences in pass@1 are measured in
percentage points (pp), and token-per-query differences are reported relative
to the full AFORTS configuration.}
\label{tab:ablation}
\centering
\small
\setlength{\tabcolsep}{5pt}
\resizebox{\textwidth}{!}{%
\begin{tabular}{lcccc}
\hline
Variant & pass@1 (\%) & $\Delta$ pass@1 (pp) & Tokens/Query & $\Delta$ Tokens (\%) \\
\hline
Full & 92.36 & -- & 4,876.65 & -- \\
w/o Analyst & 91.09 & $-1.27$ & 2,972.57 & $-39.04$ \\
w/o Instruction Refinement & 90.32 & $-2.04$ & 4,287.53 & $-12.08$ \\
w/o Pareto-MCTS & 92.10 & $-0.26$ & 4,898.29 & $+0.44$ \\
w/o Confidence-Aware Workflow Archive & 91.85 & $-0.51$ & 4,669.65 & $-4.24$ \\
\hline
\end{tabular}
}
\end{table}

As shown in Table~\ref{tab:ablation}, removing instruction refinement causes
the largest performance drop, reducing pass@1 by 2.04 points. Removing the
analyst leads to a 1.27-point decrease while reducing token usage by 39.04\%,
indicating a quality-cost trade-off for evidence-guided diagnosis. Removing
Pareto-guided MCTS results in a smaller performance decrease of 0.26 points,
but slightly increases token usage by 0.44\%. Finally, removing the
confidence-aware archive decreases pass@1 by 0.51 points. Together, these
results support complementary roles for reflective refinement, Pareto-guided
search, and confidence-aware final selection.

\section{Conclusion}
\label{sec:conclusion}
\subsubsection{Conclusion.}
We introduced AFORTS, a framework for evidence-guided agentic workflow
optimization that combines reflective refinement with Pareto-guided tree
search. AFORTS uses execution evidence and search history to guide structural
or instruction-level refinements, while Pareto summaries and varying search
preferences preserve alternative quality-cost operating points.
Confidence-aware final selection further reduces the influence of uncertain
improvements. Across six benchmarks, AFORTS achieves the highest average
score of 85.19, ranking first on five. On MBPP, it achieves 82.70\% pass@1
while reducing inference token usage by 15.6\% and inference cost by 55.7\%
relative to MaAS. Based on the observed inference savings of \$0.34 per
MBPP-sized evaluation workload, the one-time search cost of \$0.54 is
recovered after approximately two such workloads, assuming comparable usage
and pricing.

\subsubsection{Limitations and Future Work.}
Our experiments use \texttt{gpt-4o-mini} as the common execution model,
leaving the transferability of discovered workflows across different LLM
backbones for future study. We also do not evaluate whether workflows
optimized on one dataset transfer to other datasets without additional
search. AFORTS incurs a non-negligible one-time search cost, despite reducing
inference cost for the resulting workflows. Moreover, the current evaluation
focuses on mathematical reasoning, code generation, and reading comprehension,
and does not cover long-horizon interactive environments. Future work could
investigate more sample-efficient workflow evaluation, adaptive search
budgets, cross-model and cross-dataset transfer, and broader resource
constraints such as wall-clock latency and tool usage.

%
%
%
%
\bibliographystyle{splncs04}
\bibliography{references}
\end{document}